\documentclass[pdflatex,iicol,sn-mathphys-num]{sn-jnl}

\usepackage{graphicx}
\usepackage{multirow}
\usepackage{amsmath,amssymb,amsfonts}
\usepackage{amsthm}
\usepackage{mathrsfs}
\usepackage{xcolor}
\usepackage{textcomp}
\usepackage{manyfoot}
\usepackage{booktabs}
\usepackage{gensymb}
\usepackage{dsfont}
\usepackage{microtype}
\usepackage{xurl}
\usepackage{placeins}
\let\orcidlogo\undefined
\usepackage{orcidlink}
\usepackage{tcolorbox}
\tcbuselibrary{breakable,skins}

\newcommand{\burl}[1]{\url{#1}}
\theoremstyle{thmstyleone}
\newtheorem{theorem}{Theorem}

\newcounter{prompt}
\newenvironment{prompt}[1][]{%
  \refstepcounter{prompt}%
  \begin{tcolorbox}[
    enhanced, breakable,
    colback=gray!5, colframe=gray!55!black,
    boxrule=0.6pt, arc=2pt,
    left=2mm, right=2mm, top=1mm, bottom=1mm,
    fonttitle=\bfseries\small, coltitle=black, halign title=flush left,
    colbacktitle=gray!18,
    fontupper=\small\ttfamily,
    title={Prompt~\theprompt:~#1}]%
}{\end{tcolorbox}}

\begin{document}

\title[From Similarity to Evidence]{From Similarity to Evidence: Image Copy Detection by Predicting Transformation Sequences}

\author*[1,2]{\fnm{Daniil} \sur{Dorin}\,\orcidlink{0009-0004-5956-1651}}\email{dorin@advacheck.com}
\author[1,2]{\fnm{Kseniia} \sur{Varlamova}}\email{kvarlamova@advacheck.com}
\author[2]{\fnm{Andrey} \sur{Grabovoy}\,\orcidlink{0000-0002-4031-0025}}\email{andriy.graboviy@gmail.com}

\affil*[1]{\orgname{Advacheck O\"U}, \orgaddress{\city{Tallinn}, \country{Estonia}}}
\affil[2]{\orgname{Moscow Independent Research Institute of Artificial Intelligence (MIRAI)}, \orgaddress{\city{Moscow}, \country{Russia}}}

\abstract{\unboldmath Image copy detection asks whether a suspect image is a transformed copy of a reference image, a critical question in academic publishing, media verification, and e-commerce. Existing methods rely on pairwise similarity scores, which offer little interpretability and confuse visual similarity with derivability. We reformulate the problem as \emph{evidential copy detection}: the model predicts the sequence of operations from a fixed vocabulary that derives the suspect image from the reference image. An empty sequence means that no derivation exists. We propose an encoder-decoder model that recovers these sequences. We also introduce the Canonical Jaccard Index, a reconstruction metric that respects the algebraic structure of the dihedral group $D_4$ and scores non-geometric operations as an unordered set. On DomainNet and a curated multi-domain negative dataset, the models fine-tuned on hard negatives reach a lower false positive rate on content-similar negatives than similarity-based baselines. Their recall is comparable to that of these baselines and exceeds that of a widely used copy-detection descriptor on rotations, vertical flips, and composite sequences. A threshold sweep of that descriptor shows that no single similarity threshold gives both a low false positive rate and high recall. Our models need no threshold tuning. They also recover the applied operations, unlike a zero-shot vision-language model. The predicted sequence serves both as the decision and as a human-readable evidence trail that explains how the suspect image was obtained.}


\maketitle

\section{Introduction}\label{sec:intro}

The integrity of visual data is increasingly critical in scientific publishing, journalism, and media verification~\cite{dixit2024readdressing}. Unauthorized reuse and manipulation of images, ranging from rotations and color shifts to cropping and compression artifacts, remain widespread in domains where figures support claims and reproducibility~\cite{bik2018analysis, bik2016prevalence, christopher2018systematic}. Publishers have begun to screen submissions automatically: a pilot across fifteen microbiology journals found image duplications in about four percent of accepted manuscripts~\cite{chaturvedi2025asm}. This concern is particularly serious in the life sciences, where micrographs, histological sections, and radiological scans frequently provide the primary evidence supporting a study's claims~\cite{bik2016prevalence}. Medical images are also subject to confidentiality rules that do not allow their reuse without explicit permission~\cite{LI2005367}. The largest survey of biomedical publications found that nearly three quarters of the problematic figures reused the same image either unchanged or after shifting, rotation, or mirroring~\cite{bik2016prevalence}. Only the remaining quarter involved further alteration. Intentional reuse therefore rarely involves complex editing. A copied panel is rotated, mirrored, or cropped, and such simple operations are exactly what a reader fails to notice. A detector that names these operations covers most real cases and can explain each decision.

While automated systems for textual plagiarism are mature~\cite{bakhteev2019crosslang, bakhteev2023cross, avetisyan2023cross}, image plagiarism detection is less developed and faces a difficulty of its own. A true near-duplicate is defined as a pair in which one image is derivable from the other by an allowed transformation~\cite{9412849}. Such pairs must be distinguished from those that are only visually similar~\cite{dorin2025pairwise}. The 2021 Image Similarity Challenge~\cite{papakipos2022results} showed that high recall on transformed copies often comes at the cost of higher false positive rates on content-similar non-matches. Near-duplicate retrieval usually puts recall first; plagiarism detection puts a low false positive rate first. A false positive wrongly accuses an author of misconduct, so minimizing the false positive rate (FPR) on content-similar non-matches becomes a primary design constraint.

Detecting transformed copies of a reference image is known as image copy detection~\cite{papakipos2022results, pizzi2022self}. Existing pipelines typically combine a retrieval stage with pairwise similarity scoring~\cite{thyagharajan2021review, dorin2025pairwise}. Every indexed image is stored as one descriptor vector, and the suspect image is embedded with the same encoder. Its nearest neighbors are retrieved, and each candidate pair is accepted when its similarity exceeds a threshold. This design scales to large collections because the index holds one vector per image, a constraint that any replacement has to take into account. A single numerical score, however, cannot describe the exact changes that relate one image to the other. Without such a breakdown, the output lacks the transparency that editorial policies, appeals, and forensic analysis require. As in the prior work~\cite{dorin2025pairwise}, the present formulation addresses alterations produced by a closed vocabulary of geometric and photometric operations. Generative manipulations, such as deepfakes and diffusion-based synthesis, are out of scope here and form a separate, fast-growing research direction~\cite{thakur2020recent, verdoliva2020media, varlamova2025beyond}.

\begin{figure*}[tbp]
    \centering
    \includegraphics[width=\textwidth]{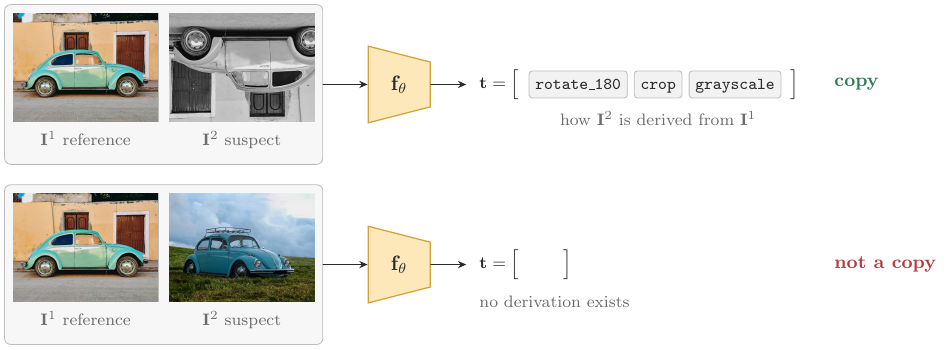}
    \caption{\textbf{Illustration of the transformation sequence prediction task.} Given a reference image $\mathbf{I}^1$ and a suspect image $\mathbf{I}^2$, the model $\mathbf{f}_\theta$ predicts the sequence of transformations $\mathbf{t}$ that converts $\mathbf{I}^1$ into $\mathbf{I}^2$. If no valid transformation sequence in $\mathcal{T}^*$ derives $\mathbf{I}^2$ from $\mathbf{I}^1$, the model predicts an empty sequence}
    \label{fig:transformation_task}
\end{figure*}

The problem is therefore reformulated as evidential copy detection. Rather than predicting a single similarity value, the model directly predicts the sequence of transformations that, when applied to a reference image, yields the suspect image. The formulation is closed-vocabulary by design. An empty sequence states that no derivation within the vocabulary exists, not that the two images are unrelated in every possible way. This reformulation offers three concrete benefits. First, it provides a direct binary decision, determined by whether the predicted sequence is empty. Second, it offers an explicit, human-readable explanation of the alterations applied to the image. Third, it makes decisions verifiable: each is based on an explicit derivation, not on a scalar score that cannot be checked. Fig.~\ref{fig:transformation_task} illustrates the setup. The model receives a reference image and a suspect image and outputs a sequence over a predefined set of operations, including rotations, flips, grayscale conversion, color jitter, cropping, and JPEG artifacts. If the suspect image cannot be obtained by any such sequence, the model outputs the empty sequence. Otherwise, it recovers the applied sequence, and the output serves both as a label and as an evidence trail.

The formulation is implemented with an encoder-decoder architecture. A Siamese encoder together with a fusion module produces a joint representation of the image pair, and a Transformer decoder autoregressively predicts the transformation sequence. Two fusion configurations are studied with the storage constraint of a deployed system in mind. One represents each image by a single vector, so the index keeps the form of a similarity-based system. The other keeps all image tokens to test whether the extra spatial information is worth the storage cost. Training proceeds in two stages. The first stage is self-supervised pre-training on multi-domain imagery: random transformation sequences are applied to images, and the model is trained to predict these sequences from the resulting pairs. Negative pairs drawn from different images serve as contrastive examples. The second stage fine-tunes on a curated set of hard negatives, that is, pairs that are visually similar but cannot be derived by any sequence from the vocabulary. This stage teaches the model to output the empty sequence and improves discrimination on realistic content-similar inputs. Evaluation uses DomainNet~\cite{peng2019moment} and a manually curated negative dataset spanning plagiarism-prone domains, including microscopy, medical imaging, textual documents, diagrams, and human faces. Discriminative performance is measured by FPR and recall. Sequence fidelity is measured by a Canonical Jaccard Index, which accounts for the algebraic equivalences among geometric operations and scores the non-geometric operations as an unordered set. Beyond the Siamese baseline of prior work, the comparison includes two released checkpoints of the self-supervised copy-detection descriptor SSCD, used without fine-tuning, and the vision-language model Qwen3-VL-4B-Instruct~\cite{bai2025qwen3vltechnicalreport} under zero-shot prompting. The latter serves as a reference point for generic multimodal prompting, not as a tuned competitor.

The main contributions of this paper are the following:
\begin{itemize}
    \item Evidential copy detection is formulated as the prediction of a transformation sequence over a fixed vocabulary of allowed operations. Derivability is defined precisely, and an empty sequence indicates that no derivation exists within the vocabulary.
    \item The formulation is implemented with an encoder-decoder model built from standard components. The methodological contribution lies in the sequence target and in a two-stage training recipe. The fine-tuning stage expands every curated hard negative into five training instances and teaches the model when to output the empty sequence.
    \item The Canonical Jaccard Index is introduced as a reconstruction metric robust to the equivalences of the dihedral group $D_4$ and to the order of non-geometric operations. A closed-form, vocabulary-aware threshold for single-step binary detection is derived.
    \item On DomainNet and a curated multi-domain negative dataset, the fine-tuned models reach a lower false positive rate on content-similar negatives than the similarity-based baselines. Their recall is comparable to that of SiamNet and above that of the copy-detection descriptor SSCD on rotations, vertical flips, and composite sequences. A threshold sweep over the scores of the larger SSCD checkpoint shows that no single similarity threshold reaches both at once for this descriptor. The proposed models also recover the applied transformations reliably, which no similarity score provides.
\end{itemize}

\section{Related Work}\label{sec:rw}
Four areas of prior work are relevant: near-duplicate and image plagiarism detection; metric learning and Siamese architectures; image forensics and manipulation detection; and Transformers and vision-language models for pairwise image reasoning.

\paragraph{Near-duplicate detection and image plagiarism}
Image retrieval and near-duplicate detection have traditionally used a fast retrieval stage followed by a pairwise refinement step. The retrieval stage combined handcrafted local descriptors such as the scale-invariant feature transform (SIFT)~\cite{lowe2004sift} and speeded-up robust features (SURF)~\cite{bay2008speeded} with content-based image retrieval pipelines~\cite{li2021recent, thyagharajan2021review}. Deep learning has largely replaced handcrafted features with learned embeddings and cosine or Euclidean thresholds, and systems dedicated to image plagiarism and duplicate detection have mostly adopted this scoring formulation~\cite{srivastava2015implag, bakhteev2021image}. Empirical studies of inappropriate image duplication in the biomedical literature~\cite{bik2016prevalence, bik2018analysis, christopher2018systematic} have motivated task-specific benchmarks and methods. So have recent reviews of integrity challenges in scientific publishing~\cite{dixit2024readdressing} and of digital image manipulation~\cite{thakur2020recent}. Notable examples include the 2021 Image Similarity Challenge~\cite{papakipos2022results}, self-supervised copy-detection descriptors such as SSCD~\cite{pizzi2022self}, and general-purpose self-supervised features such as DINOv2~\cite{oquab2024dinov2}, which are commonly reused for retrieval. Local-feature pipelines that match SIFT keypoints and verify the match geometrically with random sample consensus (RANSAC)~\cite{lowe2004sift, fischler1981ransac} remain the classical alternative. Two released SSCD checkpoints are included as baselines in Section~\ref{sec:exp}. A common limitation of scoring-based approaches is the FPR-recall trade-off: models tuned for high recall on transformed copies often misclassify content-similar but unrelated pairs as positives~\cite{papakipos2022results}. The similarity threshold also has to be chosen for each deployment. The proposed approach replaces the scalar similarity with an explicit transformation-level derivation that serves both as the detection signal and as a human-readable evidence trail.

\paragraph{Metric learning and Siamese networks}
Siamese networks~\cite{1467314, melekhov2016siamese} learn pairwise embeddings such that similar pairs are close and dissimilar pairs are far. Training relies on triplet-based formulations~\cite{schroff2015facenet} and their multi-pair extensions~\cite{NIPS2016_6b180037}, ranking-based objectives for fine-grained similarity~\cite{wang2014learning}, and a range of margin-based and structural alternatives~\cite{zhang2017range, frosst2019analyzing}. Self-supervised frameworks such as SimCLR~\cite{chen2020simple}, MoCo~\cite{he2020momentum}, Barlow Twins~\cite{zbontar2021barlow}, DeepCluster~\cite{caron2018deep}, and SwAV~\cite{caron2020unsupervised}, along with vision-language alignment models such as CLIP~\cite{radford2021learning}, provide strong domain-agnostic encoders. These are often reused for near-duplicate and retrieval tasks. More recent Siamese Transformer variants further improve robustness in retrieval and classification settings~\cite{jiang2024siamese, shabanov2024stir}. Prior work by the present authors~\cite{dorin2025pairwise} showed that, while frozen self-supervised backbones such as CLIP and Barlow Twins provide strong general-purpose embeddings, high-precision pairwise plagiarism comparison requires task-specific end-to-end training. That work introduced a Siamese architecture with a trainable fusion module and a binary classification head, optimized through a hybrid binary cross-entropy and cosine-contrastive loss. It achieved a much better precision-recall trade-off than frozen-backbone baselines. Generalization to content-similar non-matches from out-of-distribution domains, however, was limited, partly because the models were not fine-tuned on curated hard negatives. The present work retains the Siamese encoder and fusion module and replaces the binary head with a Transformer decoder over a transformation vocabulary. The learning target thus changes from ``how similar are two images'' to ``how one image is derived from another''. It also adds a supervised fine-tuning stage to close this gap.

\paragraph{Image forensics and manipulation detection}
Image forensics aims to detect manipulations such as copy-move, splicing, or region inpainting~\cite{thakur2020recent, verdoliva2020media}. A related line of work focuses on protecting sensitive content, such as medical or biometric images, from unauthorized reuse~\cite{LI2005367}. These methods typically decide whether an image has been tampered with, without a reference image, or localize forged regions within it. Operation chain detection estimates the sequence of processing operations applied to a single image, and recent work treats it as machine translation~\cite{li2023operation}. Image provenance analysis reconstructs how a set of near-duplicate images were derived from one another, typically as a directed graph~\cite{zhang2020discovering, bharati2021transformation}. Provenance methods assume that the images are related, and chain detectors work without a reference image. The setting considered here involves two images instead. Given an image pair $(\mathbf{I}^1, \mathbf{I}^2)$ returned by a retrieval stage, the question is whether the suspect image $\mathbf{I}^2$ can be derived from the reference image $\mathbf{I}^1$ under an allowed vocabulary of transformations. If so, the next question is through which sequence. The predicted sequence plays a role similar to that of a manipulation trace, but at the pair level and without requiring pixel-level tampering annotations.

\paragraph{Transformers and pairwise reasoning over images}
Vision Transformers (ViTs)~\cite{dosovitskiy2021an} and efficient convolutional backbones such as EfficientNet~\cite{tan2019efficientnet} are now standard encoders for recognition and retrieval. Transformer-based matchers such as LoFTR~\cite{sun2021loftr} demonstrate that attention between two views can recover dense geometric correspondences, and large vision-language models (VLMs) perform many vision tasks from natural-language prompts. Qwen3-VL-4B-Instruct~\cite{bai2025qwen3vltechnicalreport} is included as a zero-shot reference point for both binary plagiarism detection and transformation sequence prediction. It is not fine-tuned on the task, so the comparison in Section~\ref{sec:exp} measures what generic multimodal prompting provides, not the best that vision-language models can reach.

\section{Problem Statement}\label{sec:problem}
A dataset of triplets is considered, each consisting of a reference image, a suspect image under investigation, and the sequence of transformations applied to derive the latter from the former:
\begin{equation}
\label{eq:dataset}
\begin{aligned}
\mathcal{D} &= \{(\mathbf{I}^1_i, \mathbf{I}^2_i, \mathbf{t}_i)\}_{i=1}^N, \\
\mathbf{I}^1_i, \mathbf{I}^2_i &\in \mathbb{R}_{+}^{H \times W \times C}, \quad \mathbf{t}_i \in \mathcal{T}^*,
\end{aligned}
\end{equation}
where $\mathbf{I}^1_i$ and $\mathbf{I}^2_i$ are the reference and suspect images of the $i$-th pair, each with height $H$, width $W$, and $C$ channels, and $\mathbf{t}_i$ is the associated transformation sequence. The transformation space $\mathcal{T}$ is a finite vocabulary of basic operations, and $\mathcal{T}^*$ is the set of all finite sequences composed of elements from $\mathcal{T}$, including the empty sequence. The objective is to learn a mapping
\begin{equation}
\label{eq:objective}
\mathbf{f}_\theta: \mathbb{R}_{+}^{H \times W \times C} \times \mathbb{R}_{+}^{H \times W \times C} \rightarrow \mathcal{T}^*,
\end{equation}
that returns the empty sequence whenever no derivation within $\mathcal{T}^*$ relates the two images, and the corresponding non-empty sequence otherwise.

\paragraph{Derivability} A suspect image $\mathbf{I}^2$ is derivable from a reference image $\mathbf{I}^1$ if some sequence $\mathbf{t} \in \mathcal{T}^*$, with operation parameters drawn from the ranges in Appendix~\ref{app:ranges}, maps $\mathbf{I}^1$ to $\mathbf{I}^2$. The match is required only up to the stochastic components of the operations: the noise realization, the JPEG quality, the crop window, and the color jitter magnitudes. Supervision is given at the level of operation types. The ground-truth sequence records which operations were applied and in which order, not their parameters. The evidence returned by the model is therefore a list of operations, not a pixel-exact reconstruction. Two images related only by an operation outside $\mathcal{T}$ are, by definition, not derivable.

\section{Method}\label{sec:method}
\subsection{Proposed Method}\label{sec:method_details}
\begin{figure*}[tp]
    \centering
    \includegraphics[width=\textwidth]{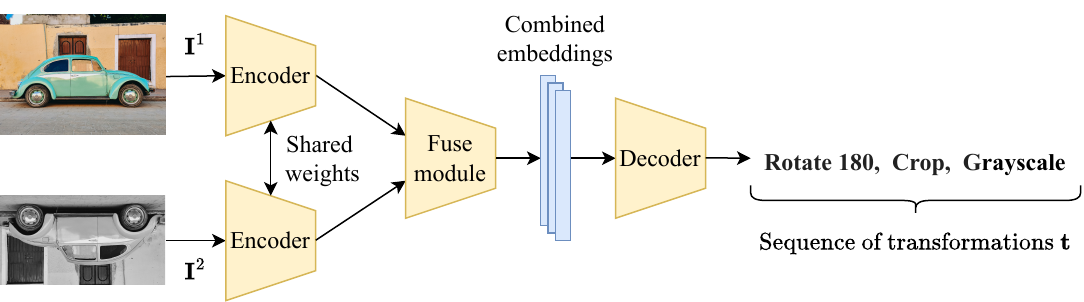}
    \caption{\textbf{The proposed architecture for transformation sequence prediction.} Architecture overview showing the Siamese encoder $\mathbf{g}$ processing input images $(\mathbf{I}^1, \mathbf{I}^2)$ into sequences of token embeddings, the fusion module $\mathbf{q}$ combining these sequences, and the decoder $\mathbf{h}$ predicting the transformation sequence $\mathbf{t}$}
    \label{fig:architecture_overview}
\end{figure*}

The proposed encoder-decoder architecture is based on a Siamese network with three core components: an encoder $\mathbf{g}$, a fusion module $\mathbf{q}$, and a decoder $\mathbf{h}$, defined as
\begin{equation}
\label{eq:components}
\begin{aligned}
\mathbf{g}&: \mathbb{R}_{+}^{H \times W \times C} \rightarrow \mathbb{R}^{n \times d}, \\
\mathbf{q}&: \mathbb{R}^{n \times d} \times \mathbb{R}^{n \times d} \rightarrow \mathbb{R}^{n' \times d'}, \\
\mathbf{h}&: \mathbb{R}^{n' \times d'} \rightarrow \mathcal{T}^*,
\end{aligned}
\end{equation}
where $\mathbf{g}$ produces a sequence of $n$ token embeddings of dimension $d$ for each input image, with $n=1$ for a single global embedding. The target transformation-prediction mapping $\mathbf{f}_\theta$ is defined as the composition
\begin{equation}
\label{eq:composition}
\mathbf{f}_\theta = \mathbf{h} \circ \mathbf{q} \circ \mathbf{g}.
\end{equation}
The complete architecture is illustrated in Fig.~\ref{fig:architecture_overview}.
\begin{table*}[tp]
\centering
\caption{Transformation vocabulary $\mathcal{T}$ with corresponding indices and descriptions. The vocabulary includes 14 tokens: 3 control tokens and 11 transformation operations.}
\label{tab:transformations}
\begin{tabular}{@{}lcl@{}}
\toprule
\textbf{Transformation} & \textbf{Index} & \textbf{Description} \\
\midrule
\texttt{[PAD]}            & 0  & Padding token \\
\texttt{[START]}          & 1  & Sequence start marker \\
\texttt{[END]}            & 2  & Sequence termination marker \\
\texttt{noop}             & 3  & Identity transformation \\
\texttt{grayscale}        & 4  & Convert to grayscale \\
\texttt{rotate\_90}       & 5  & Rotate 90\degree{} clockwise \\
\texttt{rotate\_180}      & 6  & Rotate 180\degree{} \\
\texttt{rotate\_270}      & 7  & Rotate 270\degree{} clockwise \\
\texttt{color\_jitter}    & 8  & Random color channel perturbation \\
\texttt{noise\_adding}    & 9  & Additive Gaussian noise \\
\texttt{crop}             & 10 & Random crop with fixed aspect ratio \\
\texttt{horizontal\_flip} & 11 & Mirror along vertical axis \\
\texttt{vertical\_flip}   & 12 & Mirror along horizontal axis \\
\texttt{jpeg\_artefacts}  & 13 & Apply JPEG compression artifacts \\
\bottomrule
\end{tabular}
\end{table*}
The architecture is implemented with two distinct encoder-fusion configurations, both followed by a Transformer decoder for sequence prediction.

\paragraph{ViT-based configuration} The first configuration uses ViT-B/16~\cite{dosovitskiy2021an} as the encoder:
\begin{equation}
\label{eq:vit_encoder}
\mathbf{g}: \mathbb{R}_{+}^{H \times W \times C} \rightarrow \mathbb{R}^{n \times d},
\end{equation}
where the resulting image token sequence $\mathbf{z}^i = \mathbf{g}\left(\mathbf{I}^i\right)$ for each image $\mathbf{I}^i$ is projected through a linear transformation. The fusion module then combines the projected tokens from both images with a learnable separation token $\mathbf{s} \in \mathbb{R}^{d'}$:
\begin{equation}
\label{eq:vit_fuse}
\mathbf{q}\left(\mathbf{z}^1, \mathbf{z}^2\right) = \left[\mathbf{p}(\mathbf{z}^1); \mathbf{s}; \mathbf{p}(\mathbf{z}^2)\right] \in \mathbb{R}^{(2n+1) \times d'},
\end{equation}
where $\mathbf{p}: \mathbb{R}^d \rightarrow \mathbb{R}^{d'}$ denotes the projection layer.

\paragraph{EfficientNet-based configuration} The second configuration uses EfficientNet\nobreakdash-B3~\cite{tan2019efficientnet} as the encoder:
\begin{equation}
    \label{eq:effnet_encoder}
    \mathbf{g}: \mathbb{R}_{+}^{H \times W \times C} \rightarrow \mathbb{R}^{1 \times d},
\end{equation}
producing a feature vector $\mathbf{z}^i = \mathbf{g}\left(\mathbf{I}^i\right)$ for each input image. These vectors are concatenated and projected into a token-sequence space by the fusion module:
\begin{equation}
\label{eq:effnet_fuse}
\mathbf{q}\left(\mathbf{z}^1, \mathbf{z}^2\right) = \mathbf{p}\left(\left[\mathbf{z}^1; \mathbf{z}^2\right]\right) \in \mathbb{R}^{1 \times d'},
\end{equation}
where $\mathbf{p}: \mathbb{R}^{2d} \rightarrow \mathbb{R}^{d'}$ denotes the projection operation.

The two configurations reflect a practical constraint. A plagiarism-detection system stores a representation of every indexed image, so the storage cost per image matters. The EfficientNet-based configuration represents each image by a single global vector, which keeps the index as compact as in similarity-based systems. Storing token sequences instead makes the index grow in proportion to the number of tokens. The ViT-based configuration keeps all tokens to test whether the preserved spatial structure is worth this cost.

\begin{figure*}[tp]
    \centering
    \includegraphics[width=\textwidth]{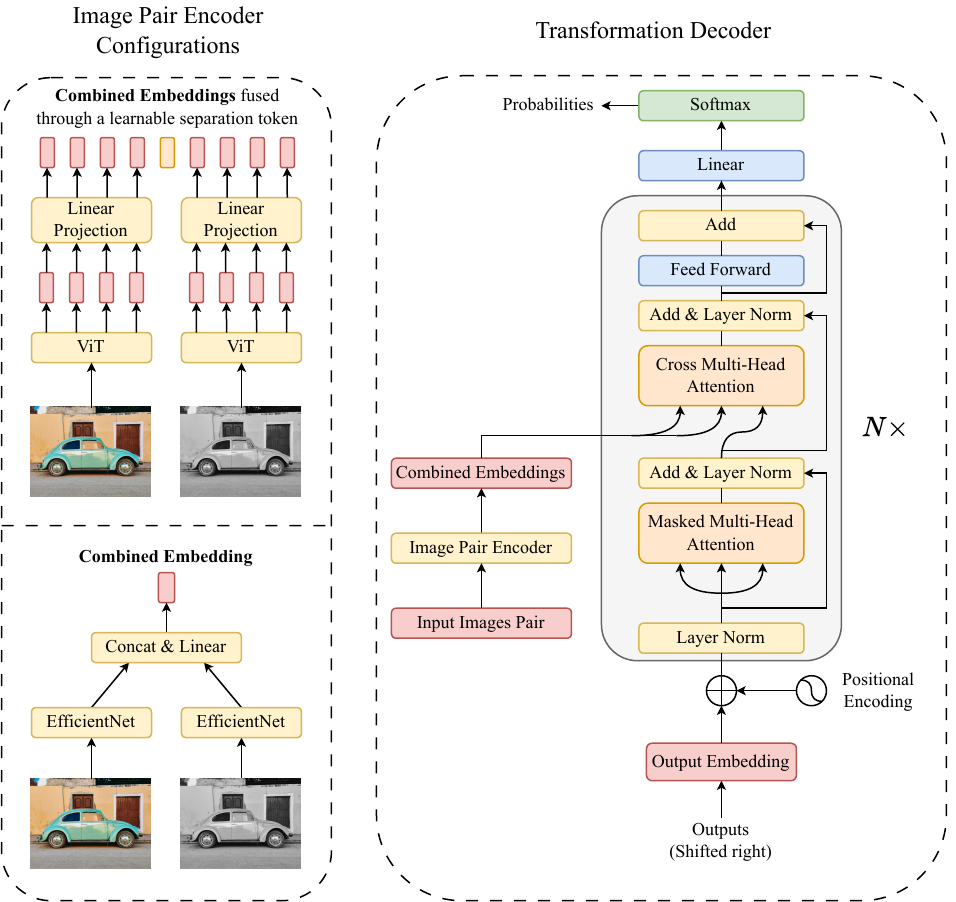}
    \caption{\textbf{Detailed architecture.} Left: the two encoder-fusion configurations, ViT-based and EfficientNet-based. Right: the Transformer decoder, which processes the fused token sequence through self-attention and cross-attention to predict the transformation sequence}
    \label{fig:architecture_details}
\end{figure*}

In both configurations, the decoder $\mathbf{h}$ consists of $N$ Transformer decoder layers and processes the fused token sequence through cross-attention to generate the transformation sequence $\mathbf{t} \in \mathcal{T}^*$. The detailed model architecture is illustrated in Fig.~\ref{fig:architecture_details}.

\subsection{Transformation Vocabulary}\label{sec:voc}
The transformation space $\mathcal{T}$ consists of basic image transformations and control tokens, defined in Table~\ref{tab:transformations}. Parameter ranges of the stochastic operations are listed in Appendix~\ref{app:ranges}. Two special cases are encoded as $\left[\texttt{[START]}, \texttt{noop}, \texttt{[END]}\right]$ for identical pairs and $\left[\texttt{[START]}, \texttt{[END]}\right]$ for pairs with no derivation.

\subsection{Loss Function}
The model is trained end-to-end using cross-entropy loss over the vocabulary $\mathcal{T}$:
\begin{equation}
\label{eq:loss}
\mathcal{L} = -\frac{1}{L} \sum_{j=1}^{L} \log P(t_j \mid \mathbf{I}^1, \mathbf{I}^2, t_1, \ldots, t_{j-1}),
\end{equation}
where $L$ is the sequence length and $P$ denotes the predicted probability of token $t_j$ given the input pair and the previously generated tokens.

\subsection{Single-step inference for binary detection}
\label{subsec:single_step_inference}

For binary plagiarism detection, full autoregressive generation of the transformation sequence is not needed. Inference is restricted to the first decoding step, which yields a similarity score in a single forward pass through the decoder $\mathbf{h}$. Let $\mathcal{T}$ denote the transformation vocabulary with cardinality $V = |\mathcal{T}|$, containing the control tokens $\texttt{[START]}$, $\texttt{[END]}$, $\texttt{[PAD]}$ and $V-3$ operational transformations. The decoder never produces $\texttt{[START]}$ or $\texttt{[PAD]}$: $\texttt{[START]}$ serves only as the input conditioning token, while $\texttt{[PAD]}$ is reserved for sequence padding. The logits of these two tokens are masked at the output, so their probabilities satisfy $p_{\texttt{[START]}} = p_{\texttt{[PAD]}} = 0$. The predictive distribution is supported on the effective output vocabulary $\mathcal{T}_{\text{out}} = \mathcal{T} \setminus \{\texttt{[START]}, \texttt{[PAD]}\}$ of cardinality $V_{\text{eff}} = V - 2$, comprising $\texttt{[END]}$ and the $V-3$ operational transformations, which include the identity token \texttt{noop}.

Given a pair of images $(\mathbf{I}^1, \mathbf{I}^2)$, the encoder $\mathbf{g}$ and fusion module $\mathbf{q}$ produce the fused embedding $\mathbf{z} = \mathbf{q}(\mathbf{g}(\mathbf{I}^1), \mathbf{g}(\mathbf{I}^2)) \in \mathbb{R}^{n' \times d'}$. The decoder $\mathbf{h}$ then computes the logits over $\mathcal{T}_{\text{out}}$ for the next token conditioned on $\texttt{[START]}$:
\begin{equation}
\boldsymbol{\ell} = \mathbf{h}(\mathbf{z}, \texttt{[START]}).
\end{equation}

The logits are converted into a probability distribution over $\mathcal{T}_{\text{out}}$ via temperature-scaled softmax:
\begin{equation}
p_k = \frac{\exp(\ell_k / \tau)}{\sum_{j \in \mathcal{T}_{\text{out}}} \exp(\ell_j / \tau)}, \quad k \in \mathcal{T}_{\text{out}},
\end{equation}
where $\tau > 0$ is a temperature parameter. The probability $p_{\texttt{[END]}}$ is the model's confidence that no derivation within $\mathcal{T}^*$ relates $\mathbf{I}^1$ and $\mathbf{I}^2$, that is, that the pair is non-plagiarized. The similarity score is therefore defined as
\begin{equation}
\operatorname{sim}(\mathbf{I}^1, \mathbf{I}^2) = 1 - p_{\texttt{[END]}}.
\end{equation}
Higher values mean lower confidence in sequence termination, and hence that at least one operational transformation is required, which indicates plagiarism.

This construction leads to a vocabulary-aware decision threshold in closed form. As shown in Appendix~\ref{app:threshold}, the choice $\theta^* = 1 - 1/V_{\text{eff}}$ is sufficient to ensure that whenever $\operatorname{sim}(\mathbf{I}^1, \mathbf{I}^2) > \theta^*$ the decoder does not select $\texttt{[END]}$, so the pair is decoded as a non-empty transformation sequence, and $\theta^*$ is moreover the largest threshold for which this holds. With $V = 14$ and $V_{\text{eff}} = V - 2 = 12$, this gives $\theta^* = 11/12 \approx 0.917$, a default that ties the binary decision to the decoding process and avoids manual threshold tuning.

\subsection{Data Sampling Strategy for Self-Supervised Pre-Training}\label{subsec:pretrain}
\begin{figure*}[tp]
    \centering
    \includegraphics[width=\textwidth]{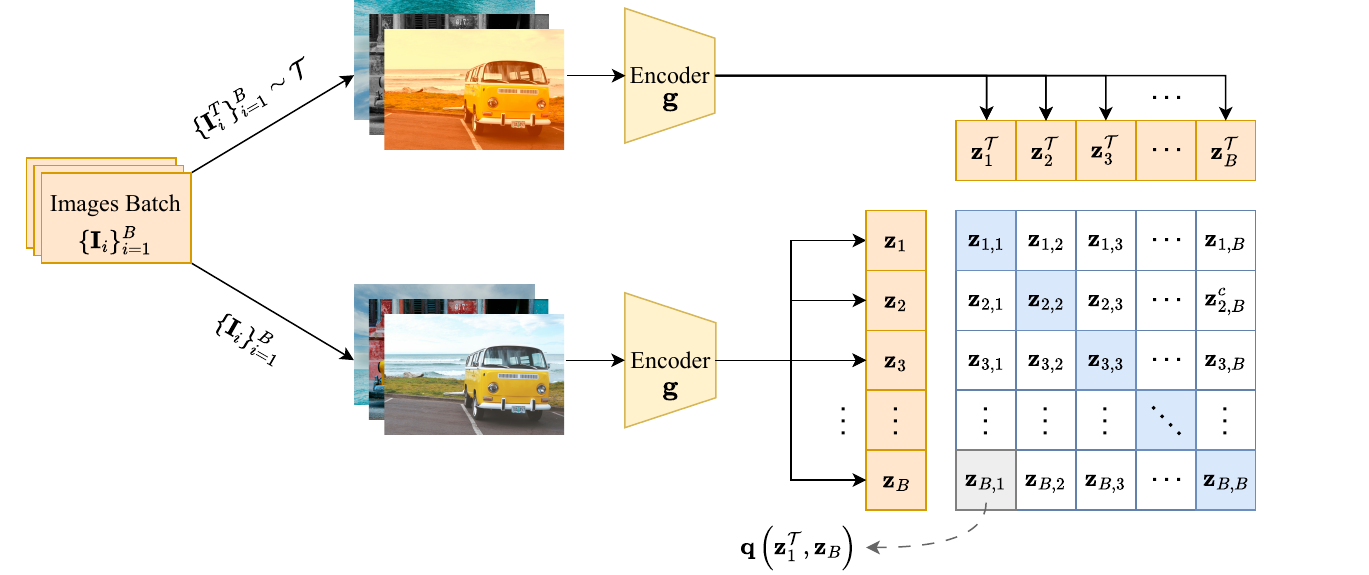}
    \caption{\textbf{Parallel augmentation strategy for transformation sequence learning.} A batch of $B$ images is transformed by the set $\mathcal{T}$ to create positive pairs $(\mathbf{I}_i, \mathbf{I}_i^\mathcal{T})$. The encoder $\mathbf{g}$ generates token-sequence embeddings for all images. Positive pairs on the diagonal represent valid transformation sequences used for self-supervised learning, while negative pairs off the diagonal provide contrastive examples of invalid transformations}
    \label{fig:parallaugs}
\end{figure*}

Inspired by contrastive learning~\cite{NIPS2016_6b180037,chen2020simple}, a batch-based sampling strategy is adopted that generates training pairs without manual annotation, as illustrated in Fig.~\ref{fig:parallaugs}. For a batch of $B$ images $\{\mathbf{I}_i\}_{i=1}^B$, transformed versions $\{\mathbf{I}_i^\mathcal{T}\}_{i=1}^B$ are created using transformations sampled from $\mathcal{T}$. Both the original and the transformed images are processed through the shared encoder $\mathbf{g}$ to produce embeddings $\{\mathbf{z}_i\}_{i=1}^B$ and $\{\mathbf{z}_i^\mathcal{T}\}_{i=1}^B$.

Positive and negative pairs are constructed as follows:
\begin{itemize}
    \item \textbf{Positive pairs} $\left( \mathbf{z}_i, \mathbf{z}_i^\mathcal{T}\right)$ are formed from embeddings of the same image before and after transformation, for which the ground-truth transformation sequence is known by construction.
    \item \textbf{Negative pairs} $\left(\mathbf{z}_j, \mathbf{z}_i^\mathcal{T}\right)$ for $i \neq j$ are formed from embeddings of different images, for which no derivation exists.
\end{itemize}

The fusion module $\mathbf{q}$ processes these embedding pairs. The decoder $\mathbf{h}$ is trained to predict the known transformation sequence for positive pairs and to output the empty sequence for negative pairs. This turns training into a contrastive task within each batch.

\subsection{Data Sampling Strategy for Supervised Fine-Tuning}\label{subsec:sft}
\begin{figure}[tbp]
    \centering
    \includegraphics[width=\columnwidth]{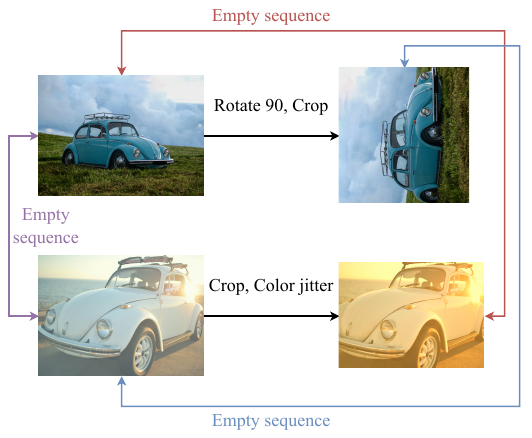}
    \caption{\textbf{Sampling scheme for supervised fine-tuning.} From a single challenging non-plagiarized pair, visually similar but unrelated, two augmented variants are generated. Combining the originals with their augmentations yields two valid transformation pairs and three hard-negative pairs, used jointly during fine-tuning}
    \label{fig:5}
\end{figure}

The self-supervised pre-training stage relies on synthetically generated image pairs with known transformation sequences and on negative pairs of different images. However, it includes no hard negatives, that is, real-world image pairs that are visually similar but cannot be related by any valid sequence from $\mathcal{T}$. For such pairs, the ground-truth transformation sequence is empty, $\mathbf{t}_{\text{empty}} = [\texttt{[START]}, \texttt{[END]}]$. Supervised fine-tuning therefore uses a curated set of hard negatives in which each base pair $(\mathbf{I}_a, \mathbf{I}_b)$ has an empty ground-truth sequence. For every such pair, random transformation sequences $\mathbf{t}_a,\,\mathbf{t}_b \in \mathcal{T}^*$ are applied independently to each image, yielding augmented versions $\tilde{\mathbf{I}}_a$ and $\tilde{\mathbf{I}}_b$. From these, five training instances are constructed, as illustrated in Fig.~\ref{fig:5}:
\begin{equation*}
\begin{aligned}
&(\mathbf{I}_a, \tilde{\mathbf{I}}_a, \mathbf{t}_a),\ (\mathbf{I}_b, \tilde{\mathbf{I}}_b, \mathbf{t}_b),\ (\mathbf{I}_a, \mathbf{I}_b, \mathbf{t}_{\text{empty}}), \\
&(\mathbf{I}_a, \tilde{\mathbf{I}}_b, \mathbf{t}_{\text{empty}}),\ (\mathbf{I}_b, \tilde{\mathbf{I}}_a, \mathbf{t}_{\text{empty}}).
\end{aligned}
\end{equation*}

This strategy preserves the role of the original hard negatives and adds positive examples built from the same images. The model thus learns both to recover the applied transformations and to reject visually similar but unrelated pairs, as plagiarism detection on real data requires.

\section{Experiments}\label{sec:exp}

 The source code, configurations, and evaluation scripts are released to support reproducibility\footnote{\url{https://github.com/DorinDaniil/Image-Transform-Predict}}.

\subsection{Evaluation Metrics}\label{subsec:metrics}

Model performance is evaluated along two complementary axes. Reconstruction fidelity is the ability to recover the applied transformation sequences. Discriminative capability is the ability to separate plagiarized pairs, whose sequence is non-empty, from non-plagiarized ones, whose sequence is empty. Standard sequence-level metrics are considered first. Let $\mathbf{t}_i$ denote the ground-truth transformation sequence for the $i$-th sample and $\hat{\mathbf{t}}_i$ the corresponding model prediction. Sequence Accuracy is defined as the fraction of samples with an exact match:
\begin{equation*}
    \text{Acc}_{\text{seq}} = \frac{1}{N} \sum_{i=1}^N \mathds{1}\big[ \hat{\mathbf{t}}_i = \mathbf{t}_i \big],
\end{equation*}
whereas Token Accuracy measures the proportion of correctly predicted tokens:
\begin{equation*}
    \begin{aligned}
    \text{Acc}_{\text{token}} &= \frac{\sum_{i=1}^{N} \sum_{j} m_{i,j}\, \mathds{1}\big[ \hat{t}_{i,j} = t_{i,j} \big]}{\sum_{i=1}^{N} \sum_{j} m_{i,j}}, \\
    m_{i,j} &= \mathds{1}\big[ t_{i,j} \neq \texttt{[PAD]} \,\lor\, \hat{t}_{i,j} \neq \texttt{[PAD]} \big].
    \end{aligned}
\end{equation*}
However, both metrics compare sequences token by token and ignore equivalences among image manipulations. The non-geometric operations do not commute exactly in pixel space: JPEG compression followed by additive noise differs from noise followed by compression. Their order, however, is not reliably identifiable from the image pair. A metric that penalizes order errors measures the random order drawn by the generator, not the quality of the evidence. The metric should therefore score the set of non-geometric operations. More importantly, rotations and flips form the dihedral group $D_4$~\cite{pmlr-v48-cohenc16}, which consists of four rotations and four reflections, so distinct sequences produce identical images. For example, $[\texttt{horizontal\_flip}, \texttt{vertical\_flip}]$ and $[\texttt{rotate\_180}]$ yield indistinguishable outputs, yet standard metrics treat them as entirely different predictions.

To account for these equivalences, a canonical normalization mapping $\mathcal{C}(\cdot)$ is introduced that maps equivalent sequences to one representation. Any subsequence of geometric operations is reduced to a single canonical token by computing its combined effect as a linear transformation on centered image coordinates. Each operation is represented by a $2\times2$ matrix, and the composition of a sequence $[o_1, \dots, o_k]$ is given by the matrix product
\begin{equation}
    \mathbf{M} = \mathbf{M}_{o_k} \cdot \ldots \cdot \mathbf{M}_{o_2} \cdot \mathbf{M}_{o_1},
\end{equation}
where the order of multiplication reflects the sequential application of transformations. The resulting matrix $\mathbf{M}$ identifies an element of $D_4$. All non-identity elements are mapped to seven canonical tokens: three pure rotations \texttt{geom\_r90}, \texttt{geom\_r180}, and \texttt{geom\_r270}; two axis-aligned reflections \texttt{geom\_fh} and \texttt{geom\_fv}; and two diagonal reflections \texttt{geom\_fh\_r90} and \texttt{geom\_fv\_r90}. The identity transformation is excluded because it carries no evidence.

All non-geometric operations are treated as unordered set elements. They include the photometric operations \texttt{grayscale} and \texttt{color\_jitter}, the noise-based operations \texttt{jpeg\_artefacts} and \texttt{noise\_adding}, and the structural operation \texttt{crop}. Both the ground-truth and the predicted sequences are therefore mapped to normalized sets $\mathcal{C}(\mathbf{t}_i), \mathcal{C}(\hat{\mathbf{t}}_i) \subseteq \mathcal{T}_{\text{canon}}$, where $\mathcal{T}_{\text{canon}}$ is the union of the seven geometric tokens and the non-geometric tokens. Reconstruction fidelity is then quantified by the micro Jaccard Index, equivalent to Intersection over Union:
\begin{equation}
    \text{Canonical Jaccard} = \frac{\sum_{i=1}^{N} \big| \mathcal{C}(\hat{\mathbf{t}}_i) \cap \mathcal{C}(\mathbf{t}_i) \big|}{\sum_{i=1}^{N} \big| \mathcal{C}(\hat{\mathbf{t}}_i) \cup \mathcal{C}(\mathbf{t}_i) \big|}.
\end{equation}
By construction, the Canonical Jaccard Index is invariant to the order of non-geometric operations and to algebraic equivalences within $D_4$, and it rewards partial recovery.

\subsection{Training Process}\label{subsec:training}
\paragraph{Self-supervised pre-training}
Both ViT-B/16 and EfficientNet\nobreakdash-B3 variants are trained end-to-end in the self-supervised pre-training phase described in Section~\ref{subsec:pretrain}. In both variants the decoder $\mathbf{h}$ has $N = 3$ layers. Training uses DomainNet~\cite{peng2019moment}, a large-scale multi-domain dataset of about $586\,000$ images spanning the six domains Clipart, Infograph, Painting, Quickdraw, Real, and Sketch. The data are split 80/10/10 into train, validation, and test sets.

Image pairs are generated by sampling transformation sequences from the vocabulary $\mathcal{T}$ in Table~\ref{tab:transformations}. Transformations that would map an image to itself are excluded, since identity is represented by the explicit \texttt{noop} token. The \texttt{grayscale} operation is applied only to color images, verified by channel variance. All models are optimized with AdamW and a MultiStep learning-rate scheduler; the full configuration is listed in Appendix~\ref{app:training}.

\paragraph{Supervised fine-tuning}
Both variants then undergo supervised fine-tuning (SFT) with the hard-negative sampling strategy of Section~\ref{subsec:sft}. The fine-tuning data is a manually curated set of visually similar but non-plagiarized image pairs, whose ground-truth sequence is empty. The pairs span seven plagiarism-prone domains: microbiological imagery, medical images, textual documents, diagrams and graphs, human faces, hand-drawn sketches, and photographs. Each base pair yields five training instances, so a batch of $B$ base pairs produces $5B$ examples per step. The hyperparameters are listed in Appendix~\ref{app:training}.

\paragraph{Curated negative dataset}
The curated dataset is organized by domain. Candidate pairs were collected from the authors' internal collections by nearest-neighbor retrieval over image embeddings, so that the two images of a pair share content, layout, or style. The vision-language model Qwen3.5-9B assigned every image to one of the seven domains, the pairs were sampled uniformly across domains, and every pair was inspected manually. For fine-tuning, 10\,000 base pairs per domain were used, 70\,000 in total. The curated dataset is split 80/10/10 into fine-tuning, validation, and test pairs, and all results are reported on the test split.

\subsection{Evaluation}
Final evaluation uses the test splits of DomainNet~\cite{peng2019moment} and of the curated negative dataset described in Section~\ref{subsec:training}, which cover the six DomainNet domains and the seven plagiarism-prone domains. Binary discrimination between plagiarism and non-plagiarism is measured by FPR and recall. Sequence-level reconstruction fidelity is measured by the Canonical Jaccard Index of Section~\ref{subsec:metrics}.

We evaluate our architecture with two encoders: ViT-B/16, denoted Ours-ViT, and EfficientNet\nobreakdash-B3, denoted Ours-EffNet. Each is tested at two stages. The suffix \texttt{-pre} denotes the model after self-supervised pre-training, while \texttt{-sft} denotes the model after supervised fine-tuning on hard negatives. We compare against three families of baselines. SiamNet is the similarity-based Siamese model of~\cite{dorin2025pairwise}, evaluated at the same two stages as SiamNet-pre and SiamNet-sft. SSCD~\cite{pizzi2022self} is a self-supervised copy-detection descriptor trained on the data of the 2021 Image Similarity Challenge~\cite{papakipos2022results} and a standard baseline for image copy detection. The two checkpoints recommended by its authors are evaluated. SSCD denotes \texttt{sscd\_disc\_mixup}, the default ResNet-50 model, whose size is close to that of Ours-EffNet. SSCD-large denotes \texttt{sscd\_disc\_large}, the ResNeXt-101 model released as the higher-accuracy alternative. Both are used with their released weights, which is how such descriptors are deployed. Their training augmentations cover most of $\mathcal{T}$, namely crops, horizontal flips, right-angle rotations, color jitter, grayscale conversion, and JPEG compression. They also include blur, arbitrary-angle rotations, and overlays of text and emoji; only vertical flips and additive noise are absent. The descriptors have therefore seen nearly the whole vocabulary during training, together with manipulations outside it. Fine-tuning them on our data would make them one more task-specific similarity model instead of a public reference. The effect of fine-tuning a similarity-based model on the curated hard negatives is therefore measured by SiamNet-sft. Qwen3-VL-4B-Instruct~\cite{bai2025qwen3vltechnicalreport} is a vision-language model evaluated zero-shot with the prompts of Appendix~\ref{app:prompts}, which list the allowed transformations and fix the output format. SiamNet and the SSCD models return a score only, so they appear in the FPR and recall comparisons but not in the sequence-reconstruction tables.

We use a unified evaluation protocol across all models. FPR is measured on non-plagiarized, or negative, pairs. For each DomainNet domain, we generate $5\,000$ pairs of distinct images from the same domain, so that no transformation sequence relates them. FPR is the fraction of these pairs incorrectly classified as plagiarized. On the curated dataset, FPR is measured on the held-out negative pairs of each domain. Recall is measured on plagiarized, or positive, pairs. For each domain and transformation, whether simple or composite, we sample $1\,000$ source images, apply the transformation, and measure the fraction correctly identified as plagiarized. No decision threshold is tuned on our data. The proposed models flag a pair as plagiarized unless \texttt{[END]} is the most probable token at the first decoding step; the threshold $\theta^*$ of Section~\ref{subsec:single_step_inference} is a sufficient condition for this rule. SiamNet thresholds its predicted match probability at 0.5, and the VLM answers with a binary label. Both SSCD models use the similarity threshold of 0.75 that their authors suggest for the default checkpoint, as detailed in Appendix~\ref{app:baselines}.

\paragraph{Discriminative performance: FPR}
Tables~\ref{table:fpr_domainnet} and~\ref{table:fpr_negative} show the FPR by domain. On DomainNet, all task-specific models achieve a low FPR. The curated dataset is harder because its pairs are visually similar but unrelated. Here, fine-tuning is essential: pre-trained models fail on several domains, while fine-tuned models keep the FPR near zero. Our fine-tuned models have the lowest FPR on every domain, with Ours-ViT-sft at zero throughout. The Siamese baseline lies in between, with the largest gap to our fine-tuned models on the Text domain. At their default threshold, the two SSCD models keep the FPR near zero on DomainNet. On the curated dataset their FPR is at or below that of SiamNet-sft on every domain except Face for SSCD-large, but above that of our fine-tuned models on most domains. The largest values occur on Diagram and Text, where unrelated figures and pages share their layout, and, for SSCD-large, on Face. The zero-shot VLM performs worse than the fine-tuned models but better than the pre-trained variants on most domains. Generic prompting thus carries some discriminative signal, but not the reliability required for plagiarism detection.

\begin{figure*}[tp]
\centering
\includegraphics[width=\textwidth]{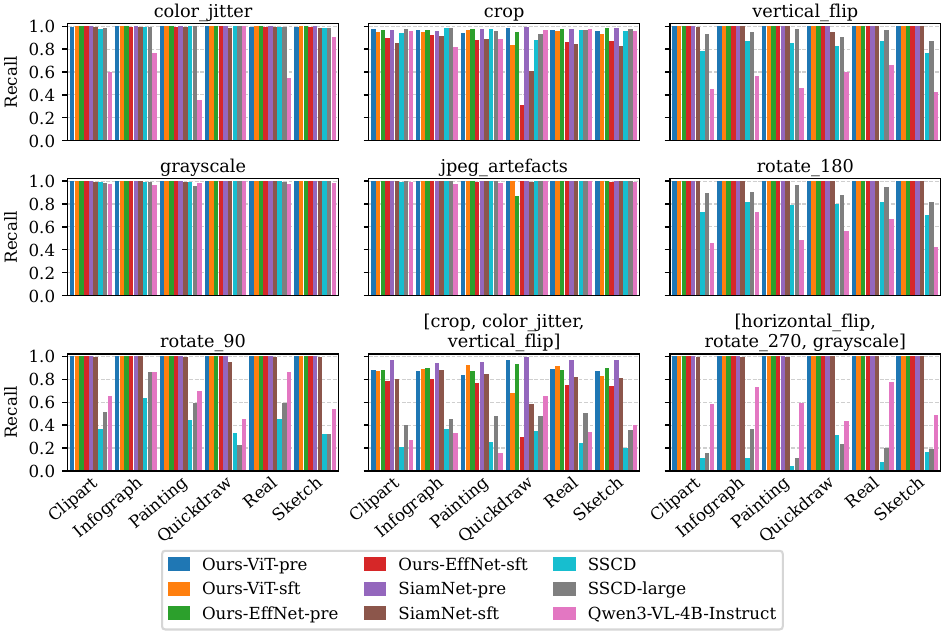}
\caption{\textbf{Recall across transformations on DomainNet.} Per-transformation recall on the DomainNet test split by domain. Each subplot corresponds to one transformation, ordered from single operations to composite sequences; the bars within each domain group denote the four proposed variants and the SiamNet, SSCD, SSCD-large, and Qwen3-VL-4B-Instruct baselines}
\label{fig:recall_domainnet}
\end{figure*}

\begin{figure*}[tp]
\centering
\includegraphics[width=\textwidth]{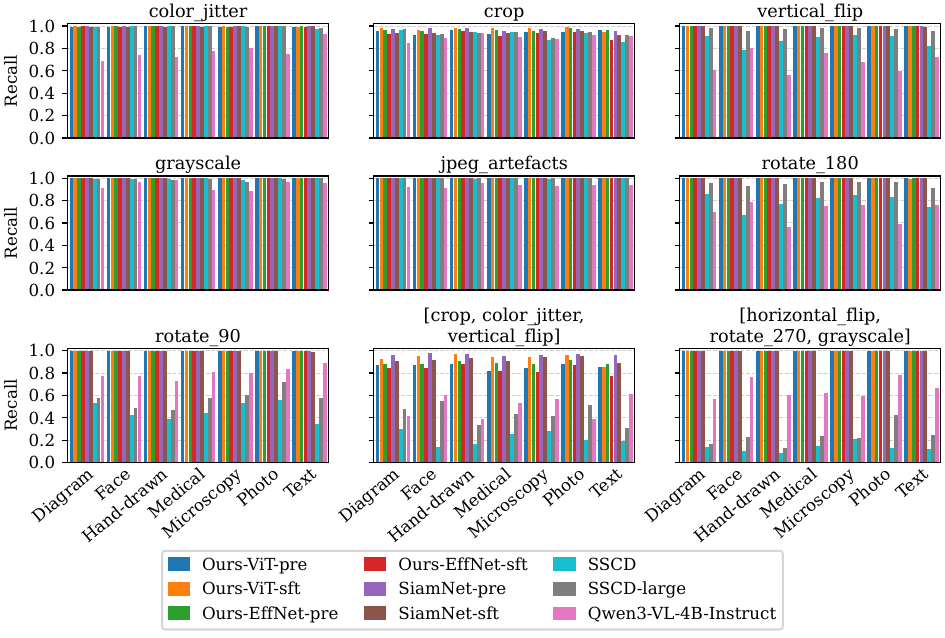}
\caption{\textbf{Recall across transformations on the curated negative dataset.} Same layout as Fig.~\ref{fig:recall_domainnet} for the seven plagiarism-prone domains}
\label{fig:recall_negative}
\end{figure*}

\paragraph{Discriminative performance: Recall}
Figs.~\ref{fig:recall_domainnet} and~\ref{fig:recall_negative} show per-transformation recall. Task-specific models, including ours and SiamNet, achieve high and stable recall across most domains and transformations. Our fine-tuned models stay on par with SiamNet on every operation except crops, alone or within a composite sequence, and above both SSCD models on rotations, vertical flips, and composite sequences. The two SSCD models keep high recall on photometric operations, JPEG compression, and single crops. This matches the random crop applied to every SSCD training image. Their recall drops on rotations, most of all by 90\degree{}, and on vertical flips, which are rare or absent in their training augmentations. It also drops on the composite sequences that contain them. SSCD-large recovers part of this loss. In contrast, the zero-shot VLM performs poorly on flips, rotations, and composite sequences. Composite sequences are the hardest for all models. For our models, \texttt{crop} is the most difficult single operation, especially on Quickdraw, where sparse line drawings lack content after cropping. The confusion analysis in Appendix~\ref{app:confusion} shows that the fine-tuned models, Ours-EffNet-sft in particular, return the empty sequence for aggressive crops instead of guessing. This is the cost of fine-tuning on hard negatives: the behavior that keeps the FPR near zero lowers recall on crops.

\begin{figure*}[tp]
\centering
\includegraphics[width=\textwidth]{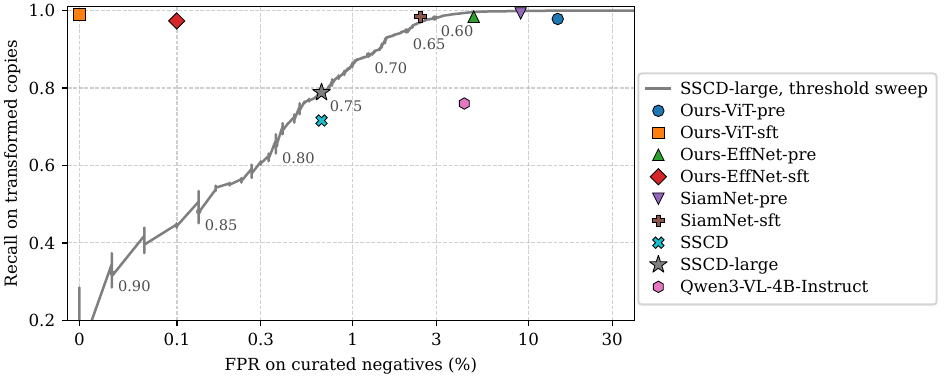}
\caption{\textbf{Recall against false positive rate on the curated test set.} The curve sweeps the cosine-similarity threshold of SSCD-large over the curated test pairs of the seven domains. Selected thresholds are marked along it, and the star marks the threshold of 0.75 used in the tables. Every other model has a fixed decision rule and is shown as one point, with recall pooled over domains and transformations and FPR pooled over domains. The FPR axis is logarithmic above 0.1\%, with zero at the left edge}
\label{fig:tradeoff}
\end{figure*}

\paragraph{Threshold trade-off of the similarity baseline}
The recall of the SSCD models depends on where the similarity threshold is set, and the raw scores of SSCD-large make this dependence explicit. Fig.~\ref{fig:tradeoff} sweeps the threshold over the curated test pairs of the seven domains and plots the pooled recall against the pooled FPR. Every other model has a fixed decision rule and appears as one point. The descriptor ranks the pairs well, so the result is not a weakness of the model but of a single operating point. A threshold that keeps the FPR near zero on content-similar negatives misses many of the transformed copies. A threshold that recovers them produces too many false positives for plagiarism detection. At the FPR of Ours-EffNet-sft, SSCD-large recovers less than half of the copies, and at the recall of the fine-tuned models its FPR exceeds that of SiamNet-sft. No threshold reaches the upper-left corner where the fine-tuned models lie. The figure illustrates, for one strong off-the-shelf descriptor, the trade-off that a single similarity threshold imposes on this benchmark: a rotated copy and an unrelated page with the same layout can receive similar scores. The proposed models do not choose such a threshold: their decision is the presence of a derivation. Fine-tuning on hard negatives teaches them when no derivation exists.

\paragraph{Sequence reconstruction fidelity}
We measure fidelity using the Canonical Jaccard Index under two protocols. The first applies a random sequence to all DomainNet test images, as reported in Table~\ref{table:jaccard_domainnet_all}. The second varies sequence length on the curated set, as reported in Table~\ref{tab:jaccard_by_length}. Our models recover operations with high accuracy, with a small drop for most models as sequences grow longer. The fine-tuned variants score below their pre-trained counterparts on Quickdraw, where crops of sparse line drawings are returned as empty sequences. This is the effect of fine-tuning noted above. The VLM performs considerably worse, especially on geometric operations. The gap holds at every sequence length, which shows that accurate sequence recovery requires task-specific training rather than generic prompting. A visualization of the learned token embeddings is given in Appendix~\ref{subsec:interpretability}.

\begin{table*}[tp]
\centering
\caption{False positive rate (FPR, \%) by model and domain on the DomainNet~\cite{peng2019moment} test set.}
\label{table:fpr_domainnet}
\begin{tabular*}{\textwidth}{@{\extracolsep{\fill}}lcccccc@{}}
\toprule
Model & Clipart & Infograph & Painting & Quickdraw & Real & Sketch \\
\midrule
Ours-ViT-sft & 0.04 & 0.02 & 0.04 & 0.20 & 0.06 & 0.08 \\
Ours-ViT-pre & 0.06 & 0.10 & 0.02 & 0.00 & 0.00 & 0.02 \\
Ours-EffNet-sft & 0.00 & 0.00 & 0.00 & 0.02 & 0.00 & 0.02 \\
Ours-EffNet-pre & 0.02 & 0.00 & 0.00 & 0.00 & 0.00 & 0.04 \\
SiamNet-sft~\cite{dorin2025pairwise} & 0.00 & 0.02 & 0.00 & 0.00 & 0.00 & 0.00 \\
SiamNet-pre~\cite{dorin2025pairwise} & 0.02 & 0.00 & 0.00 & 0.02 & 0.00 & 0.02 \\
SSCD~\cite{pizzi2022self} & 0.00 & 0.02 & 0.00 & 0.04 & 0.00 & 0.00 \\
SSCD-large~\cite{pizzi2022self} & 0.00 & 0.02 & 0.00 & 0.02 & 0.00 & 0.00 \\
Qwen3-VL-4B-Instruct~\cite{bai2025qwen3vltechnicalreport} & 0.00 & 0.00 & 0.00 & 0.20 & 0.00 & 0.00 \\
\bottomrule
\end{tabular*}
\end{table*}

\begin{table*}[tp]
\centering
\caption{False positive rate (FPR, \%) across models and domains on the curated negative dataset.}
\label{table:fpr_negative}
\begin{tabular*}{\textwidth}{@{\extracolsep{\fill}}lccccccc@{}}
\toprule
Model & Diagram & Face & Hand-drawn & Medical & Microscopy & Photo & Text \\
\midrule
Ours-ViT-sft & \textbf{0.0} & \textbf{0.0} & \textbf{0.0} & \textbf{0.0} & \textbf{0.0} & \textbf{0.0} & \textbf{0.0} \\
Ours-ViT-pre & 9.3 & 20.0 & 3.9 & 13.9 & 18.5 & 9.7 & 24.5 \\
Ours-EffNet-sft & 0.1 & \textbf{0.0} & \textbf{0.0} & \textbf{0.0} & \textbf{0.0} & 0.5 & 0.5 \\
Ours-EffNet-pre & 3.2 & 3.3 & 2.6 & 3.6 & 6.9 & 1.0 & 10.7 \\
SiamNet-sft~\cite{dorin2025pairwise} & 1.7 & \textbf{0.0} & \textbf{0.0} & 2.0 & 2.1 & 0.5 & 11.2 \\
SiamNet-pre~\cite{dorin2025pairwise} & 6.1 & 10.0 & \textbf{0.0} & 5.9 & 14.0 & 2.4 & 17.3 \\
SSCD~\cite{pizzi2022self} & 1.6 & \textbf{0.0} & \textbf{0.0} & 0.6 & 0.1 & 0.5 & 1.5 \\
SSCD-large~\cite{pizzi2022self} & 1.5 & 3.3 & \textbf{0.0} & 0.6 & 0.1 & 0.5 & 1.0 \\
Qwen3-VL-4B-Instruct~\cite{bai2025qwen3vltechnicalreport} & 1.4 & 6.8 & \textbf{0.0} & 7.7 & 4.5 & 0.9 & 3.0 \\
\bottomrule
\end{tabular*}
\end{table*}

\begin{table*}[tp]
\centering
\caption{Canonical Jaccard Index (\%) across domains on the test split of DomainNet~\cite{peng2019moment}. For each test image, an identical sequence of transformations was applied across all models. Results for the four proposed variants are compared against the vision-language model Qwen3-VL-4B-Instruct~\cite{bai2025qwen3vltechnicalreport}.}
\label{table:jaccard_domainnet_all}
\begin{tabular*}{\textwidth}{@{\extracolsep{\fill}}lccccccc@{}}
\toprule
Model & Clipart & Infograph & Painting & Quickdraw & Real & Sketch & Overall \\
\midrule
Ours-ViT-sft    & 88.1 & 91.7 & 93.0 & 75.1 & 92.7 & 89.1 & 86.9 \\
Ours-ViT-pre    & 82.8 & 82.3 & 85.2 & 86.9 & 87.3 & 83.5 & 85.6 \\
Ours-EffNet-sft & 90.6 & 92.9 & 94.4 & 73.8 & 93.5 & 91.7 & 87.7 \\
Ours-EffNet-pre & \textbf{91.4} & \textbf{93.9} & \textbf{95.2} & \textbf{97.6} & \textbf{94.6} & \textbf{93.1} & \textbf{95.0} \\
Qwen3-VL-4B-Instruct~\cite{bai2025qwen3vltechnicalreport} & 18.6 & 20.0 & 22.9 & 6.8  & 22.0 & 11.7 & 15.9 \\
\bottomrule
\end{tabular*}
\end{table*}

\begin{table*}[tp]
\centering
\caption{Canonical Jaccard Index (\%) by transformation sequence length on a manually curated test set with 1000 samples per length from the seven plagiarism-prone domains. These are microbiological imagery, medical images, textual documents, diagrams/graphs, human faces, hand-drawn sketches, and photographs.}
\label{tab:jaccard_by_length}
\begin{tabular*}{\textwidth}{@{\extracolsep{\fill}}lccccc@{}}
\toprule
Model & Length = 1 & Length = 2 & Length = 3 & Length = 4 & Length = 5 \\
\midrule
Ours-ViT-sft    & 92.2 & \textbf{97.6} & \textbf{95.6} & \textbf{95.3} & \textbf{93.4} \\
Ours-ViT-pre    & 79.6 & 88.6 & 83.1 & 79.1 & 74.4 \\
Ours-EffNet-sft & \textbf{97.7} & 96.9 & 95.5 & 93.0 & 91.5 \\
Ours-EffNet-pre & 96.2 & 95.3 & 93.1 & 90.7 & 88.8 \\
Qwen3-VL-4B-Instruct~\cite{bai2025qwen3vltechnicalreport} & 15.0 & 13.4 & 16.3 & 17.9 & 18.8 \\
\bottomrule
\end{tabular*}
\end{table*}

\section{Discussion}\label{sec:disc}
Reformulating image plagiarism detection as transformation-sequence prediction offers three practical advantages, each supported by the experiments. First, conditioning the decision on whether the predicted sequence is empty, together with fine-tuning on hard negatives, keeps the false positive rate on content-similar non-matches near zero, below that of every similarity-based baseline. The cost in recall is small compared with what a similarity threshold imposes. The threshold sweep of SSCD-large shows that this descriptor has to choose between the two on this benchmark. The fine-tuned models, in contrast, keep recall comparable to that of SiamNet and above that of SSCD on rotations, vertical flips, and composite sequences. Second, the predicted sequence provides a human-readable explanation of how the suspect image was altered. The output therefore gives evidence, not only a decision. Finally, the model reconstructs these sequences accurately across domains and lengths. This holds despite the equivalent derivations allowed by the dihedral group $D_4$ and the unidentifiable order of the non-geometric operations.

Several limitations remain, each pointing to future work. First, the transformation vocabulary $\mathcal{T}$ is fixed and closed. The vocabulary was selected from an analysis of real plagiarism cases in our collections. It covers the manipulations that occur most often there and that often go unnoticed, in line with the survey of biomedical publications discussed in Section~\ref{sec:intro}. Images altered by operations outside $\mathcal{T}$, such as arbitrary-angle rotation, perspective warping, inpainting, or generative edits, cannot be explained by definition. An arbitrary-angle rotation, for instance, also requires a choice of how the emptied border is filled, which makes the operation ambiguous. The reference-based setting is a design choice: the method answers whether a suspect image is derived from a given reference, which is the question raised in plagiarism and reuse checks. Deciding without a reference whether an image was generated or manipulated is a different problem with its own literature~\cite{varlamova2025beyond}. Extending the vocabulary to parameterized geometric operations and to further photometric manipulations is the next step. The sequence target supports new operations without changing the architecture.

Second, the predicted sequence identifies which operations were applied, not their parameters, such as crop coordinates or color jitter magnitudes. Predicting the parameters together with the operations is planned as the next work on this task.

Third, the experimental design relies on a synthetic transformation generator at training time and a curated dataset of hard negatives at fine-tuning time. The Canonical Jaccard Index and the multi-domain test split reduce the risk of overfitting to a narrow setting. Real plagiarism cases edited to evade detection would be a stronger test.

Fourth, the vision-language model was evaluated zero-shot only. No fine-tuned VLM was trained, so the gap to Qwen3-VL-4B-Instruct measures what generic prompting provides, not what a vision-language model adapted to the task could reach. The comparison does show that compact task-specific models are sufficient for the task and practical to deploy; they are one to two orders of magnitude smaller, as reported in Appendix~\ref{app:params}.

Finally, every model was trained with a single seed, so small differences between the proposed variants should not be read as a ranking. Likewise, the two fusion designs give the decoder different amounts of spatial information. After fine-tuning, the ViT-based configuration detects cropped copies more reliably, whether the crop is applied alone or within a composite sequence. However, the two configurations also differ in backbone, so this gain cannot be attributed to the fusion alone. Alternative pairwise interaction mechanisms were not ablated.

\section{Conclusion}\label{sec:concl}
This paper introduces evidential copy detection, a new formulation of image copy detection. The model predicts the sequence of transformations from a fixed vocabulary that derives one image from another. An empty sequence indicates that no such derivation exists. The task is addressed with an encoder-decoder architecture comprising a Siamese encoder, a fusion module, and a Transformer decoder. The model is trained by self-supervised pre-training on synthetic sequences and supervised fine-tuning on hard negatives. The Canonical Jaccard Index is further introduced as a reconstruction-fidelity metric that respects the algebraic equivalences of $D_4$ and scores non-geometric operations as an unordered set. A closed-form, vocabulary-aware threshold for single-step binary detection is also derived. Experiments on DomainNet and a curated multi-domain dataset show that the fine-tuned models reach a lower false positive rate on content-similar negatives than the similarity-based baselines. Their recall is comparable to that of SiamNet and above that of the two SSCD checkpoints on rotations, vertical flips, and composite sequences. A threshold sweep of the larger SSCD checkpoint shows that a single similarity threshold cannot reach both for this descriptor on this benchmark. The fine-tuned models also recover the applied operations reliably. These results are a step toward transparent image plagiarism detection in which the model output serves both as a decision and as an interpretable evidence trail.

\backmatter

\section*{Statements and Declarations}

\bmhead{Funding}
The authors received no specific funding for this work.

\bmhead{Competing interests}
Daniil Dorin and Kseniia Varlamova are employed by Advacheck O{\"U}, which develops plagiarism-detection software. The authors declare no other competing interests.

\bmhead{Ethics approval and consent to participate}
Not applicable. The study involved no human participants; all images were taken from existing collections.

\bmhead{Consent for publication}
Not applicable. The article contains no identifiable images of persons.

\bmhead{Data availability}
The DomainNet dataset~\cite{peng2019moment} used for the multi-domain evaluation is publicly available and can be accessed at \url{http://ai.bu.edu/M3SDA/}.
The curated multi-domain negative dataset used for supervised fine-tuning and for the evaluation on the seven plagiarism-prone domains was built from an internal collection of the authors' organization. Confidentiality and licensing terms do not allow public release of the source images. Access requests can be sent to the corresponding author and are subject to these terms. The construction protocol, sampling procedure, and dataset counts are described in Section~\ref{subsec:training}, and all quantitative results are reported in full.

\bmhead{Materials availability}
Not applicable.

\bmhead{Code availability}
The source code, training configurations, and evaluation scripts for all experiments are publicly available at \url{https://github.com/DorinDaniil/Image-Transform-Predict}.

\bmhead{Author contributions}
Daniil Dorin: Conceptualization, Methodology, Software, Validation, Investigation, Formal analysis, Writing~-- original draft, Writing~-- review \& editing. Kseniia Varlamova: Writing~-- review \& editing, Methodology, Data curation. Andrey Grabovoy: Writing~-- review \& editing, Supervision.

%% appendix figures and tables continue the numbering of the main text (journal rule)
\newcounter{mainfig}\setcounter{mainfig}{\value{figure}}
\newcounter{maintab}\setcounter{maintab}{\value{table}}
\begin{appendices}
\setcounter{figure}{\value{mainfig}}\setcounter{table}{\value{maintab}}
\renewcommand{\thefigure}{\arabic{figure}}
\renewcommand{\thetable}{\arabic{table}}
\makeatletter
\renewcommand\@hangfrom[1]{\noindent#1}
\def\@seccntformat#1{\appendixname~\csname the#1\endcsname:\enspace}
\makeatother
\section{Training configurations}\label{app:training}
Tables~\ref{table:training_params} and~\ref{table:sft_params} report the hyperparameters of the self-supervised pre-training stage and of the supervised fine-tuning stage, respectively. Both stages use AdamW with a MultiStep learning-rate scheduler.
\begin{table*}[tp]
\centering
\caption{Training hyperparameters for self-supervised pre-training.}
\label{table:training_params}
\begin{tabular*}{\textwidth}{@{\extracolsep{\fill}}lccccc@{}}
\toprule
Encoder type & Learning Rate & Weight Decay & Scheduler Milestones & Batch Size ($B$) & Epochs \\
\midrule
ViT-B/16        & $0.001$ & $0.01$ & $[20, 40]$ & $32$ & $100$ \\
EfficientNet\nobreakdash-B3 & $0.001$ & $0.01$ & $[5, 10, 25, 40]$  & $32$ & $50$ \\
\bottomrule
\end{tabular*}
\end{table*}
\begin{table*}[tp]
\centering
\caption{Training hyperparameters for supervised fine-tuning.}
\label{table:sft_params}
\begin{tabular*}{\textwidth}{@{\extracolsep{\fill}}lccccc@{}}
\toprule
Encoder type & Learning Rate & Weight Decay & Scheduler Milestones & Batch Size ($B$) & Epochs \\
\midrule
ViT-B/16        & $0.0001$ & $0.01$ & $[20, 40]$ & $32$ & $40$ \\
EfficientNet\nobreakdash-B3 & $0.0001$ & $0.01$ & $[5, 10]$  & $16$ & $15$ \\
\bottomrule
\end{tabular*}
\end{table*}

\section{Proof of the detection threshold}\label{app:threshold}
The following result formalizes the vocabulary-aware threshold used for single-step binary detection in Section~\ref{subsec:single_step_inference}, expressed through the similarity score $\operatorname{sim}(\mathbf{I}^1, \mathbf{I}^2) = 1 - p_{\texttt{[END]}}$ defined there.

\begin{theorem}[Sufficient condition for non-empty sequence prediction]
\label{thm:threshold}
Let $\mathcal{T}_{\mathrm{out}} \subseteq \mathcal{T}$ denote the effective output vocabulary, which excludes the control tokens $\mathtt{[START]}$ and $\mathtt{[PAD]}$. The cardinality of this set is $V_{\mathrm{eff}} = |\mathcal{T}| - 2$. Let $p_k$ denote the probability assigned to token $k$ by the decoder. We define the similarity score between two images as $\operatorname{sim}(\mathbf{I}^1, \mathbf{I}^2) = 1 - p_{\mathtt{[END]}}$.

The model predicts a non-empty transformation sequence whenever $\mathtt{[END]}$ is not the maximum-probability token. A sufficient condition for this is to set the decision threshold to $\theta^*$. This value represents the supremum of all thresholds $\theta$ such that any similarity score strictly greater than $\theta$ guarantees the decoder will not select $\mathtt{[END]}$:
\begin{equation}
\begin{aligned}
\theta^* &= \sup \Big\{ \theta \in [0, 1] \;\Big|\; \operatorname{sim}(\mathbf{I}^1, \mathbf{I}^2) > \theta \\
&\qquad\quad \land\; p_{\mathtt{[END]}} < \max_{k \in \mathcal{T}_{\mathrm{out}}} p_k \Big\} = 1 - \frac{1}{V_{\mathrm{eff}}}.
\end{aligned}
\end{equation}
\end{theorem}

\begin{proof}
The proof proceeds in two parts.

\textbf{Part 1: The condition holds at $\theta^* = 1 - 1/V_{\text{eff}}$.}

Suppose $\operatorname{sim} > 1 - 1/V_{\text{eff}}$. By the definition $\operatorname{sim} = 1 - p_{\texttt{[END]}}$, this is equivalent to $p_{\texttt{[END]}} < 1/V_{\text{eff}}$. Assume, for contradiction, that $p_{\texttt{[END]}} = \max_{k \in \mathcal{T}_{\text{out}}} p_k$. Then $p_k \leq p_{\texttt{[END]}} < 1/V_{\text{eff}}$ for all $k \in \mathcal{T}_{\text{out}}$, so
\begin{equation}
\sum_{k \in \mathcal{T}_{\text{out}}} p_k < V_{\text{eff}} \cdot \frac{1}{V_{\text{eff}}} = 1,
\end{equation}
which contradicts the normalization $\sum_{k \in \mathcal{T}_{\text{out}}} p_k = 1$ (the masked tokens contribute zero by construction). Therefore $p_{\texttt{[END]}} < 1/V_{\text{eff}}$ implies $p_{\texttt{[END]}} < \max_{k \in \mathcal{T}_{\text{out}}} p_k$, and the condition is satisfied at $\theta^* = 1 - 1/V_{\text{eff}}$.

\textbf{Part 2: $\theta^* = 1 - 1/V_{\text{eff}}$ is the supremum.}

Suppose there exists $\theta' < 1 - 1/V_{\text{eff}}$ also satisfying the condition. Consider the uniform distribution over $\mathcal{T}_{\text{out}}$: $p_k = 1/V_{\text{eff}}$ for all $k \in \mathcal{T}_{\text{out}}$. The corresponding similarity score equals $\operatorname{sim} = 1 - 1/V_{\text{eff}}$. Since $\theta' < 1 - 1/V_{\text{eff}}$, it follows that $\operatorname{sim} > \theta'$, which by assumption implies $p_{\texttt{[END]}} < \max_{k \in \mathcal{T}_{\text{out}}} p_k$. However, under the uniform distribution, $p_{\texttt{[END]}} = 1/V_{\text{eff}} = \max_{k \in \mathcal{T}_{\text{out}}} p_k$, yielding a contradiction.

Therefore, no threshold $\theta < 1 - 1/V_{\text{eff}}$ can satisfy the condition, and $\theta^* = 1 - 1/V_{\text{eff}}$ is the supremum.
\end{proof}

\section{Prompts for the vision-language baseline}\label{app:prompts}
The prompts below are used to query Qwen3-VL-4B-Instruct~\cite{bai2025qwen3vltechnicalreport} for binary plagiarism detection and for transformation-sequence prediction. Each enumerates the allowed transformation set, fixes a strict output format, and forbids additional commentary.

\begin{prompt}[Binary plagiarism detection using Qwen3-VL-4B-Instruct~\cite{bai2025qwen3vltechnicalreport}.]
\label{prompt:qwen3vl_plagiarism}
\textbf{USER:} You are an expert in image forensics. Determine whether Image B is a plagiarized version of Image A, meaning it was obtained by applying only the following allowed transformations to Image A: Geometric: \texttt{"rotate\_90"}, \texttt{"rotate\_180"}, \texttt{"rotate\_270"}, \texttt{"horizontal\_flip"}, \texttt{"vertical\_flip"};
Photometric: \texttt{"grayscale"}, \texttt{"color\_jitter"};
Structural: \texttt{"crop"};
Noise/compression: \texttt{"noise\_adding"}, \texttt{"jpeg\_artefacts"}.
If Image B can be produced from Image A using any combination of these operations (in any order, without requiring any disallowed operation), output \texttt{1}.
If Image B involves any other transformation (e.g., perspective warp, object removal, inpainting, or unrelated content), output \texttt{0}.
Output only a single digit: \texttt{1} or \texttt{0}. Do not add any other text, explanation, or punctuation.
\end{prompt}

\begin{prompt}[Transformation sequence prediction using Qwen3-VL-4B-Instruct~\cite{bai2025qwen3vltechnicalreport}.]
\label{prompt:qwen3vl_transform}
\textbf{USER:} You are given two images: Image A (original) and Image B (transformed). Your task is to predict the sequence of transformations applied to Image A to obtain Image B, using only the following allowed operations:
\texttt{"noop"}, \texttt{"grayscale"}, \texttt{"rotate\_90"}, \texttt{"rotate\_180"}, \texttt{"rotate\_270"}, \texttt{"color\_jitter"}, \texttt{"noise\_adding"}, \texttt{"jpeg\_artefacts"}, \texttt{"crop"}, \texttt{"horizontal\_flip"}, \texttt{"vertical\_flip"}.
The sequence may contain zero, one, or multiple transformations applied in order.
If Image A and Image B are identical, return: \texttt{["noop"]}.
If Image B can be obtained by applying a sequence of the allowed transformations (in the correct order), return that sequence as a JSON list, e.g.: \texttt{["color\_jitter", "noise\_adding", "rotate\_270", "horizontal\_flip"]}.
If the transformation from Image A to Image B requires any operation not in the allowed list (e.g., blur, resize, perspective distortion, custom warping, etc.), or if the images are unrelated, return an empty list: \texttt{[~]}.
Output only the JSON list. Do not add explanations, comments, or extra text.
\end{prompt}

\section{Confusion analysis per transformation}\label{app:confusion}
\begin{figure*}[tp]
    \centering
    \includegraphics[width=\textwidth]{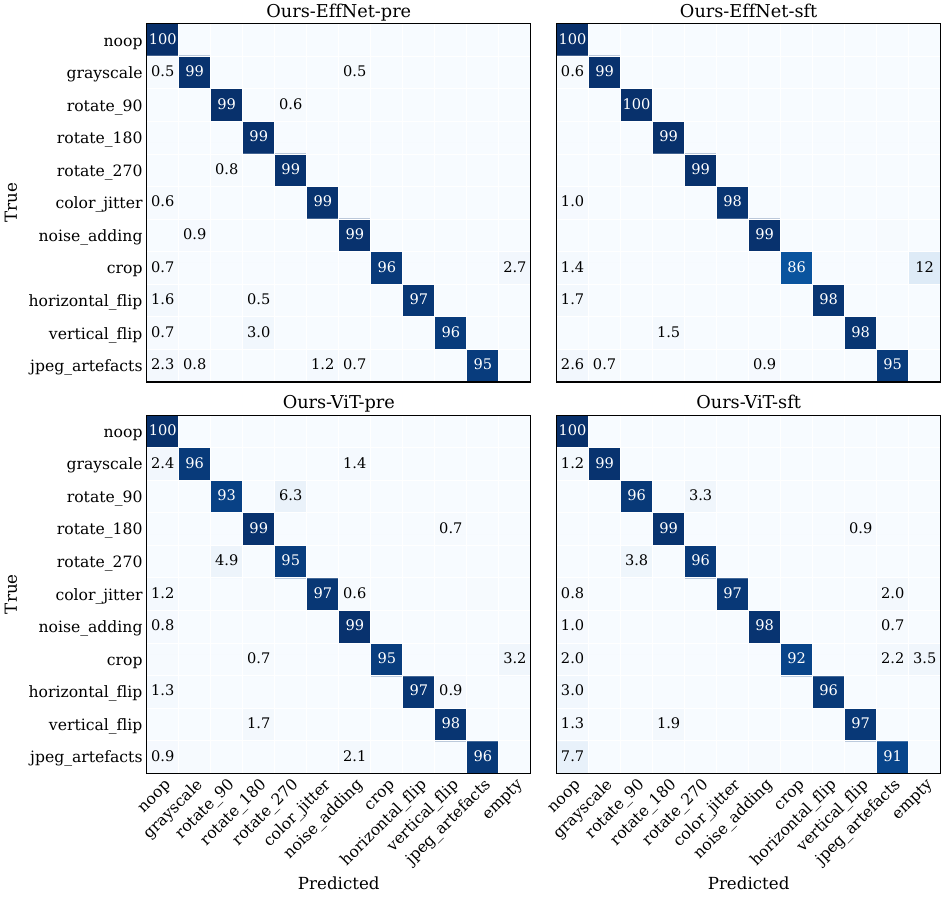}
    \caption{\textbf{Per-transformation confusion matrices on DomainNet color images.}
    Row-normalized confusion (\%) with the applied operation in rows and the
    predicted token in columns, for the four proposed variants, each panel titled by its model name. The
    \texttt{empty} column denotes pairs for which the model predicts no transformation; cells below 0.5\% are left blank.
    The dominant diagonal across all variants indicates reliable
    recovery of individual transformations}
    \label{fig:token_confusion}
\end{figure*}

We conduct a per-token confusion analysis. We sample $5\,000$ color images from the DomainNet~\cite{peng2019moment} test split. We exclude grayscale images, as applying \texttt{grayscale} to them is indistinguishable from \texttt{noop}. For each image, we independently apply every operation from the vocabulary $\mathcal{T}$ using the same parameters as the recall protocol. We then compare the predicted token with the ground-truth token. The special label \texttt{empty} indicates that the model predicts no transformation.
Fig.~\ref{fig:token_confusion} shows the row-normalized confusion matrices for our four models. All models show a strong diagonal, so they recover the applied operation correctly in most cases. The errors are concentrated in a few interpretable groups. First, the model occasionally confuses \texttt{rotate\_90} and \texttt{rotate\_270}. It is hard to distinguish opposite rotations on near-symmetric content. Second, the photometric and compression operations, namely \texttt{color\_jitter}, \texttt{noise\_adding}, and \texttt{jpeg\_artefacts}, are occasionally interchanged. Finally, \texttt{crop} is the most error-prone token. Its failures follow two patterns due to training for a low false positive rate. For small crops that barely change the image, the model predicts \texttt{noop}. For aggressive crops, the model predicts \texttt{empty} rather than making an uncertain guess. This conservative behavior is strongest in the fine-tuned variants, particularly Ours-EffNet-sft. The models have learned not to predict a transformation without strong evidence, which aligns with their low false positive rates shown in Table~\ref{table:fpr_negative}.

\section{Interpretability of token embeddings}\label{subsec:interpretability}
\begin{figure*}[tp]
    \centering
    \includegraphics[width=\textwidth]{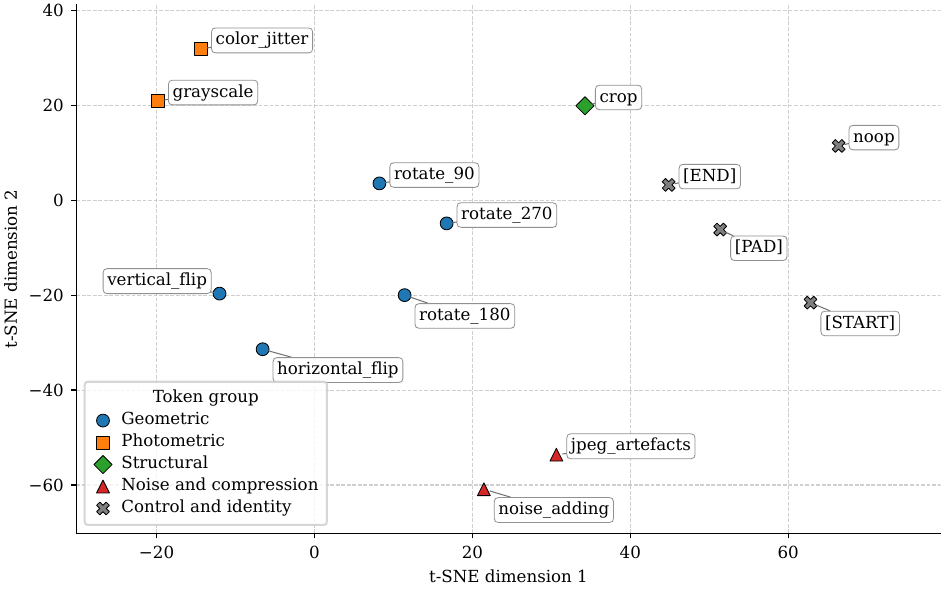}
    \caption{\textbf{t-SNE visualization of transformation token embeddings after fine-tuning.} The model organizes tokens into meaningful clusters: rotations and flips, color jitter and grayscale, crop on its own, and compression together with noise, while the control tokens and \texttt{noop} lie apart, as expected. Marker colors and shapes denote the token groups}
    \label{fig:tsne_transforms}
\end{figure*}

To assess whether the model learns semantically meaningful representations of transformations, the 512-dimensional token embeddings produced by the Ours-ViT-sft model are visualized. The embeddings of all 14 tokens from the transformation vocabulary $\mathcal{T}$, are projected into two dimensions using t-distributed stochastic neighbor embedding (t-SNE). The resulting layout in Fig.~\ref{fig:tsne_transforms} reveals a clear semantic organization. Geometric operations, namely rotations and flips, cluster together. The photometric transformations \texttt{grayscale} and \texttt{color\_jitter} form a distinct group; the structural operation \texttt{crop} forms a separate single-token cluster. The noise-related operations \texttt{noise\_adding} and \texttt{jpeg\_artefacts} form another tight group. The control tokens \texttt{[START]}, \texttt{[END]}, and \texttt{[PAD]}, along with the identity operation \texttt{noop}, are well separated from all content-modifying transformations, which matches their role in the sequence. This structure, learned without explicit supervision on transformation relationships, indicates that the model groups transformations by similarity.

\section{Parameter ranges of the operations}\label{app:ranges}
Table~\ref{tab:ranges} lists the parameter ranges of the stochastic operations in the released transformation generator. The recall protocol uses the same settings, except that the crop margin is drawn between zero and 15\% of the side length. Rotations, flips, and grayscale conversion have no parameters.
\begin{table*}[tp]
\centering
\caption{Parameter ranges of the stochastic operations in $\mathcal{T}$.}
\label{tab:ranges}
\begin{tabular}{@{}lll@{}}
\toprule
Operation & Parameter & Range \\
\midrule
\texttt{color\_jitter}   & brightness, contrast, saturation, and hue factors & 0.3 each \\
\texttt{noise\_adding}   & standard deviation of the Gaussian noise        & 5--20 in 8-bit intensity units \\
\texttt{crop}            & margin removed on each side                     & 3--15\% of the side length \\
\texttt{jpeg\_artefacts} & JPEG quality factor                             & 20--70 \\
\bottomrule
\end{tabular}
\end{table*}

\section{Settings of the SSCD baseline}\label{app:baselines}
Two released checkpoints~\cite{pizzi2022self} are used without fine-tuning: \texttt{sscd\_disc\_mixup}, a ResNet-50 with a 512-dimensional descriptor, and \texttt{sscd\_disc\_large}, a ResNeXt-101 32$\times$4d with a 1024-dimensional descriptor. Each image is resized so that its shorter side has 288 pixels, as recommended by the authors, and embedded into an L2-normalized descriptor. A pair is scored by the cosine similarity of the two descriptors. The decision threshold is 0.75 for both models, the value the authors state for \texttt{sscd\_disc\_mixup} as a high-precision operating point on their copy-detection benchmark. They give no separate value for the large checkpoint. The threshold is therefore not tuned on our data, and the same descriptors and threshold are used on both test sets. The threshold sweep in Fig.~\ref{fig:tradeoff} uses the raw similarities of SSCD-large on the curated test pairs and does not depend on this choice.

\section{Model sizes}\label{app:params}
Table~\ref{tab:model_sizes} summarizes the size of each evaluated model as a number of parameters. For each proposed model the \texttt{-pre} and \texttt{-sft} variants share the same architecture and therefore the same parameter count.
\begin{table}[htbp]
\centering
\caption{Number of parameters of the evaluated models.}
\label{tab:model_sizes}
\begin{tabular}{@{}lr@{}}
\toprule
Model & Parameters \\
\midrule
Ours-ViT                                                  & 98.8\,M \\
Ours-EffNet                                               & 24.9\,M \\
SiamNet~\cite{dorin2025pairwise}                          & 13.1\,M \\
SSCD~\cite{pizzi2022self}                                 & 24.6\,M \\
SSCD-large~\cite{pizzi2022self}                           & 44.2\,M \\
Qwen3-VL-4B-Instruct~\cite{bai2025qwen3vltechnicalreport} & 4.4\,B \\
\bottomrule
\end{tabular}
\end{table}
\end{appendices}

\bibliography{references}

\end{document}